\documentclass{article} 
\usepackage{iclr2027_conference,times}
\setcitestyle{numbers,square,comma,sort&compress}

\usepackage{amsmath,amsfonts,bm}

\def\eqref#1{equation~\ref{#1}}

\def\1{\bm{1}}

\DeclareMathAlphabet{\mathsfit}{\encodingdefault}{\sfdefault}{m}{sl}
\SetMathAlphabet{\mathsfit}{bold}{\encodingdefault}{\sfdefault}{bx}{n}

\usepackage{hyperref}
\usepackage{url}
\usepackage{graphicx}
\usepackage{booktabs}
\usepackage{multirow}
\usepackage{ragged2e}

\title{Uncertainty or Learned Correlation? Training-Specific Feature Associations Shape Predicted Uncertainty}

\author{Ciaran Bench\\ Department of Data Science and AI\\ National Physical Laboratory\\ Teddington, UK\\ \texttt{ciaran.bench@npl.co.uk} \And Stefan Haufe\\ Physikalisch-Technische Bundesanstalt (PTB), Berlin, Germany\\ Technische Universit\"at Berlin, Berlin, Germany\\ Charit\'e--Universit\"atsmedizin Berlin, Berlin, Germany \AND Spencer Thomas \& Philip Aston\\ Department of Data Science and AI\\ National Physical Laboratory\\ Teddington, UK }
\iclrfinalcopy
\begin{document}

\maketitle
\lhead{}
\pagestyle{plain}
\begin{abstract}
Uncertainty estimates from deep learning models are often interpreted as reflecting meaningful properties of the input, such as noise or ambiguity. However, some uncertainty quantification (UQ) techniques are susceptible to learning training-specific associations between input features and predicted uncertainty. This will affect the generalisability of the uncertainty estimates if these associations are not present in unseen test data. Yet common UQ evaluation strategies do not typically consider the generalisability of the learned correlations. We emphasise the significance of these effects with a controlled intervention-based evaluation that probes the sensitivity that learned uncertainty has to training context. We vary how the same synthetic feature is represented during training: as a cue that co-occurs with noisier labels, as a balanced in-distribution feature, or as an out-of-distribution augmentation at test time only. We find that the uncertainty response to this feature when applied to signals depends strongly on training context: it increases most consistently, and with the largest relative magnitude, when the feature co-occurs with noisier labels in training, increases less significantly when represented equally across data classes, and has variable impact on uncertainty magnitude over repeat training runs when introduced as an out of distribution feature. These results emphasise that learned uncertainty is not just an estimate of task difficulty; it is itself a learned parameter that can encode feature associations from the training distribution. Therefore, this work broadly motivates the need to account for feature associations in UQ (e.g. through causal analysis) to design more effective protocols for assessing the generalisability of uncertainty reliability.
\end{abstract}

\section{Introduction}
While deep learning has considerable potential to perform a wide range of tasks, the risk of poor performance on previously unseen data hinders the deployment of models in practical settings. This is particularly the case in medical applications, where strict requirements for accuracy, robustness, and generalisability are imposed to ensure positive patient outcomes. Uncertainty quantification (UQ) can be used to facilitate deployment by providing an indicator of trustworthiness in a model's prediction \cite{he2026survey}. This, for instance, can help users flag predictions likely to be unreliable and prompt additional human review of the data. With that said, some UQ methods pose uncertainty estimation as a loss-based optimisation task. Like any learned predictor, the uncertainty estimator may overfit to feature associations in the training data that do not generalise in distinct, previously unseen environments \cite{castro2020causality}. This may affect the generalisability of the predicted uncertainties and their practical utility as \textit{ex ante} indicator of prediction error/trustworthiness post-deployment.

To illustrate this, we consider a common approach to UQ in deep learning where a model is parameterised to output the parameters of a probability distribution, and optimised using a likelihood-based loss \cite{valdenegro2022deeper,bench2025uncertainty}. For example, the Gaussian negative log-likelihood (GNLL) loss (Eq. \ref{eq:gnll}) can be used to learn the parameters of a Gaussian distribution of possible predictions for a regression task: 
\begin{equation}
   L_\text{GNLL} = \frac{1}{2}(\text{log}(\sigma^2) + \frac{(y-\mu)^2}{\sigma^2}),
   \label{eq:gnll}
\end{equation}
where $y$ is the ground truth, $\mu$ is the predicted mean, and $\sigma$ is the predicted standard deviation, where uncertainty may be expressed as $\sigma^2$. Here, the model ideally learns to associate feature representations that correspond with higher prediction error with higher variance values (i.e. the model learns calibrated uncertainties). 
The variance predicted here is commonly
interpreted as input-dependent aleatoric uncertainty, representing noise or variability inherent in the data \cite{kendall2017uncertainties}.
Consequently, it is treated as an indicator of ambiguity, signal informativeness, or prediction difficulty. However, Gaussian negative-log-likelihood training does not guarantee that the learned variance depends on these factors (e.g. it is susceptible to overfitting along with other drawbacks), and the optimisation can produce poor or uncalibrated variance estimates \cite{stirn2023faithful}. 

\subsection{Training-environment framing}
We aim to distinguish between mechanisms that generate predictive variability and observable features that are merely associated with that variability in a particular training environment. Here we consider a case study of blood pressure regression in wearable photoplethysmography (PPG described in Section \ref{sec:bpreg}). The variance term of the GNLL encourages the model to assign larger predicted variance to
input features  associated with larger prediction errors.

However, the GNLL does not distinguish between features that remain informative of predictive variability across deployment environments and features that are merely associated with larger errors in the training data. Consequently, any detectable feature that predicts error magnitude may be encoded into $\sigma^{2}(X)$, regardless of whether the feature has a causal relationship with an underlying source of uncertainty.

This is relevant for PPG based blood pressure prediction, which may be interpreted as an anti-causal prediction task. In a simplified representation, blood pressure $Y$ and other physiological or measurement-related variables $Z$ contribute to the generation of an observed PPG time series signal $X$. Some components of $Z$ may also influence blood pressure, such that \begin{equation} Z \longrightarrow Y \longrightarrow X, \qquad Z \longrightarrow X.  \end{equation}
In the causal graph, an arrow \(A \rightarrow B\) indicates that \(A\) is a direct cause of \(B\). Thus, \(Y \rightarrow X\) denotes that blood pressure causally influences the observed PPG signal, while \(Z \rightarrow Y\) and \(Z \rightarrow X\) indicate that the variables represented by \(Z\) influence both blood pressure and the PPG signal. The graph is therefore read as: physiological and measurement-related factors \(Z\) affect blood pressure \(Y\), and both \(Z\) and \(Y\) contribute to the generation of the observed signal \(X\).
The model predicts in the reverse direction by estimating $P(Y \mid X)$. Using Bayes' theorem,

\begin{equation}
P(Y \mid X)
=
\frac{
P(X \mid Y)P(Y)
}{
P(X)
},
\end{equation}
where the likelihood $P(X\mid Y)$ implicitly marginalises over $Z$. Thus, the conditional variance of $Y$ given $X$ may depend on the target population $P(Y)$, $P(Z\mid Y)$, and the mechanisms $P(X \mid Y,Z)$ through which blood pressure and other factors generate the observed PPG. Yet, a GNLL optimised model is not guaranteed to distinguish features that mechanistically influence predictive variance from features that are merely associated with larger prediction errors. So it may learn statistical correlations in the training distribution, which are not guaranteed to generalise in other environments (which may be described by a different $P(X \mid Y,Z)$, $P(Z|Y)$, or $P(Y)$).

With that said, a feature does not have to cause the target or its underlying variability to legitimately inform predicted uncertainty. The distinction here, then, is not simply whether a feature is causal, but whether the association that makes it informative remains stable across environments.

\subsection{Related work and our contributions}
Related works have connected uncertainty quantification with spurious correlations, but typically from different perspectives than the one considered here. Wimmer \cite{wimmer2025trust} showed that predicted uncertainties change with respect to the presence of spurious shortcuts in the model's training data. They do not investigate spurious correlations in the predicted uncertainties themselves. Santilli \cite{santilli2024spurious} showed that spurious features shared biases between UQ scores and correctness functions that can distort the evaluation of UQ methods in language models, highlighting vulnerabilities in benchmark design rather than in the learned uncertainty estimator itself. Ye \cite{ye2025improving} used uncertainty-aware modelling to identify and mitigate spurious correlations for group robustness, treating uncertainty as a signal for biased predictive behaviour. 

In contrast, our focus is on whether learned uncertainty estimates are influenced by feature associations from the training distribution that may not generalise to test data. \textbf{In this sense, we study feature associations underpinning the estimates of uncertainties, rather than using UQ to study this phenomenon in generic prediction tasks.}



Our contributions are as follows:
\begin{itemize}
\item Using a controlled feature intervention in PPG-based blood pressure regression, we show that learned uncertainty estimates can depend on training-specific feature associations.
\item We demonstrate that the same feature produces qualitatively different uncertainty responses depending on training context.
\item Following this, we argue that UQ evaluation should consider feature associations, and that uncertainty should not be automatically interpreted as an indicator of intrinsic task difficulty or data quality without careful validation of the causal mechanisms at play.
\end{itemize}

\section{Methods}
\label{sec:methods}
\subsection{Blood pressure regression}
\label{sec:bpreg}
PPG is an optical sensing modality that measures changes in blood flow at the vascular periphery \cite{allen2007photoplethysmography}. Here, near infrared light is used to illuminate the tissue, where the amount of light that is transmitted/backscattered changes over time due to the changes in the optical properties of the tissue that occur with pulsatile flow. These changes are typically encoded/measured as 1D time series. Higher blood pressure is associated with higher arterial stiffness, which affects blood flow and consequently the properties of these PPG time series. This provides a mechanism for predicting blood pressure from PPG time series \cite{charlton2022assessing}.

There are several works demonstrating the use of deep learning models for this task \cite{gonzalez2023benchmark,maqsood2022survey,paviglianiti2022comparison}. They are advantageous in the context of wearable PPG devices, as, in principle, these models are capable of processing the large quantities of data produced by these devices which may enable continuous monitoring. This is appealing for monitoring conditions like hypertension, which are not always effectively monitored using infrequent cuff-based measurements \cite{ons2023hypertension,krakoff2016blood}.

Aligned with another study, \cite{bench2025uncertainty}, we use a custom split of the preprocessed version of the VitalDB dataset  \cite{wang2023pulsedb}. From this dataset, we extracted 10‑second PPG segments sampled at 125 Hz, together with the corresponding reference systolic and diastolic blood pressure values (SBP and DBP) derived from arterial blood pressure signals. The dataset enables both calibration-based evaluation where data from the same patients may appear across different splits, and a calibration-free evaluation where splits consist of entirely distinct subjects with no patient overlap. These are referred to as VitalDB “calib” and “calibfree,” respectively. We consider the calib variant here as another work showed it resulted in better predictive performance and uncertainty calibration in \cite{bench2026systematic}. We use a ResNet18 architecture trained with a dropout rate of 5\% (learning rate 7e-6). We train with early stopping with a patience of 3 epochs. All other implementation details are the same as those reported in \cite{bench2025uncertainty}. The training, validation, and test sets are composed of 418,986, 40,673, and 51,720 samples respectively. We run five repeat trainings for each experiment. For each repeat, we use the same random seed across a given run for all experiments to control weight initialisation and order of training data. We use a different seed for each repeat (i.e. all experiments for run 1 have the same seed, while all experiments in run 2 share the same seed that is different from that used in run 1).

\subsection{Imposing feature associations}

We use feature intervention analysis to understand the effect training-specific feature associations can have on UQ. Here, the same kind of feature is imposed onto the training set in three distinct ways: one where it co-occurs with high uncertainty examples, one where it is absent from the training data, and one where its representation is balanced across noisy and non-noisy labels (see Table \ref{tab:uq_spurious_experiments}).

\begin{figure}
    \centering
    \includegraphics[trim={0cm 0cm 0 0cm},clip, width=0.9\linewidth]{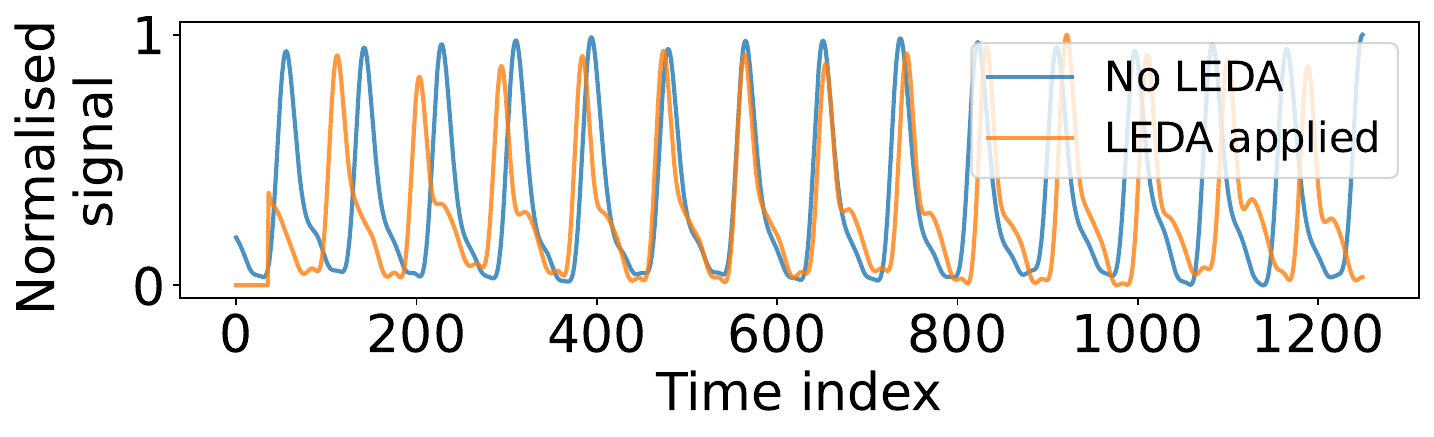}
    \caption{Two non-corresponding time series where one has LEDA (orange) and the other without LEDA (blue).}
    \label{fig:leda_ex}
\end{figure}

In the first case, we add random Gaussian noise parameterised with a standard deviation of 30 mmHg to 50 \% of the training labels. The added noise raises the intrinsic aleatoric uncertainty of these examples. We also zero-out the first 36 elements (3 \%) of the time series with noisy labels (see Fig. \ref{fig:leda_ex}). We refer to this as leading edge discontinuity augmentation (LEDA). The zeroed elements represent an artefact that could in principle emerge due to complications with data acquisition/recording - though here it manifests in an artificial/synthetic way affecting only noisy signals. This experiment is referred to as EXP:LEDA. A small fraction of the time series' elements were zeroed to try and ensure that the feature would have a small or negligible effect on the inherent (aleatoric) predictive uncertainty, but would nonetheless be detectable by the model. The results of one of the experiments (EXP:BALANCED described later) validates this to some extent. During training, the presence of LEDA indicates increased target variance. At test time, however, the trained model is evaluated on two test sets \textit{without} the corresponding label noise: one set referred to as T1 which contains unaugmented time series and one referred to as T2 which is the same set as T1 but where LEDA is applied to all examples. This allows us to evaluate whether the model retains this training-specific association. We evaluate corresponding differences in uncertainty magnitude between the two sets (i.e. \textbf{T2-T1}), and compute the mean, median, and absolute mean of the shifts over the test set, as well as the percentage of examples with a positive change in uncertainty. Empirical bootstrapping was performed on these metrics (10,000 paired resamples), and the differences were found to be statistically significant (95 \% confidence interval).

In the second case, we train on time series \textit{without} LEDA, but also use noisy labels like in EXP:LEDA (50\% noisy, 50\% non-noisy); this experiment is referred to as EXP:NONLEDA. The evaluation of the experiments is the same as EXP:LEDA. This helps to evaluate how presenting LEDA as an out of distribution (OOD) feature may influence uncertainty. 

Finally, we train a model on a dataset with noise applied to half of the training labels (as in previous experiments), with LEDA applied to only half of the noisy subset and half of the non-noisy subset. This is referred to as EXP:BALANCED and helps show the effect that zeroing elements can have on predicted uncertainty when LEDA is in the training set, but not added in such a way that it co-occurs with noisy labels only. This represents a control experiment in our feature intervention analysis. Again, here, the evaluation follows the same procedure as the other experiments.

In the hypothetical scenario where LEDA time series are the majority data class, applying LEDA could make the feature representations of signals more representative of the majority data class, therefore, resulting in lower uncertainty; here, we use balanced data classes for the training data in EXP:LEDA to mitigate these effects.


\begin{table}[t]
\caption{Summary of experiments.}
\label{tab:uq_spurious_experiments}
\begin{tabular}{p{0.2\textwidth} p{0.50\textwidth} p{0.28\textwidth}}
\toprule
\textbf{Experiment} & \textbf{Train-time setup} & \textbf{Evaluation procedure} \\
\midrule

EXP:LEDA &
Add random Gaussian noise (standard deviation 30 mmHg) to 50\% of training labels to increase uncertainty. Apply leading edge discontinuity augmentation (LEDA) by zeroing the first 36 elements (\(\approx 3\%\)) of the time series with noisy labels.
&
\multirow[t]{3}{=}{\justifying
Two test sets are used for evaluation, T1 and T2. These are composed of the same underlying set of measurements and therefore correspond with one another. T2 has LEDA applied whereas T1 does not. Compare T1 uncertainty magnitude with T2.
} \\
\cline{1-2}

EXP:NONLEDA &
Model trained without LEDA, but with the same ratio of noisy/non-noisy labels as EXP:LEDA.
& \\
\cline{1-2}

EXP:BALANCED &
Model trained with the same ratio of noisy/non-noisy labels as EXP:LEDA, but here LEDA is applied to half of each subset (equal representation across data classes).
& \\

\bottomrule
\end{tabular}
\end{table}

\subsection{UQ techniques}
UQ methods in deep learning aim to provide an estimate of the degree of doubt in the quantity of interest, known as the measurand. Common approaches are inspired by various modelling frameworks, e.g. Bayesian or frequentist approaches. Here, we use the Gaussian Negative Log Likelihood (GNLL) as it provides a convenient means to study the effects of feature associations on UQ, as uncertainties are modelled as a learned model output. 

The GNLL approach is implemented by parameterising the model to have four output nodes, where two output the standard deviations $\sigma_{\text{SBP}}$ and $\sigma_{\text{DBP}}$ of the Gaussian distributions for systolic and diastolic blood pressure, while the others output the corresponding means $\mu_{\text{SBP}}$ and $\mu_{\text{DBP}}$. The model is optimised using the sum of Eq. \ref{eq:gnll} for each BP value as the loss. Uncertainty here is expressed as $\sigma^2$.

\section{Results and discussion}
It is clear from the results in Tables \ref{tab:shift_comparison_5} and \ref{tab:label_noise_5} (which show the various measures for the change in uncertainty with the application of LEDA) that the effect LEDA has on the magnitude of uncertainties at test time changes depending on the feature associations in the training set. Here, the mean and median of the shift in uncertainty magnitude when adding LEDA tend to be larger than the other experiments when the model is trained such that LEDA co-occurs with noisy labels (EXP:LEDA). The percentage of all examples exhibiting a positive shift is also higher for all runs of the EXP:LEDA experiment compared to all other experiments.

\begin{table}[h]
\centering
\caption{Percentage change in uncertainty and MAE between T1 and T2. Positive values indicate an increase for the LEDA signal (T2) relative to the non-LEDA signal (T1).}
\label{tab:shift_comparison_5}
{\scriptsize
\begin{tabular}{llcc}
\hline
\textbf{Experiment} & \textbf{Target}
& \textbf{Mean Uncertainty Shift (\%)}
& \textbf{MAE Shift (\%)} \\
\hline

LEDA Run 1
& DBP & 8.41 & 3.59 \\
& SBP & 8.25 & 8.64 \\
\hline

LEDA Run 2
& DBP & 6.77 & 1.60 \\
& SBP & 7.21 & 2.22 \\
\hline

LEDA Run 3
& DBP & 6.93 & -0.49 \\
& SBP & 6.49 & -0.59 \\
\hline

LEDA Run 4
& DBP & 5.94 & 0.61 \\
& SBP & 5.76 & 1.41 \\
\hline

LEDA Run 5
& DBP & 6.03 & 3.44 \\
& SBP & 6.05 & 5.62 \\
\hline

NONLEDA Run 1
& DBP & 2.61 & 3.07 \\
& SBP & 2.66 & 6.99 \\
\hline

NONLEDA Run 2
& DBP & -5.73 & 17.16 \\
& SBP & -5.52 & 23.57 \\
\hline

NONLEDA Run 3
& DBP & 0.20 & -0.25 \\
& SBP & 0.20 & -0.17 \\
\hline

NONLEDA Run 4
& DBP & -3.74 & 4.96 \\
& SBP & -3.67 & 5.85 \\
\hline

NONLEDA Run 5
& DBP & -0.27 & 0.00 \\
& SBP & -0.27 & 0.17 \\
\hline

BALANCED Run 1
& DBP & 1.02 & 0.00 \\
& SBP & 1.17 & 0.42 \\
\hline

BALANCED Run 2
& DBP & 0.14 & -0.12 \\
& SBP & 0.13 & 0.00 \\
\hline

BALANCED Run 3
& DBP & -0.08 & 0.00 \\
& SBP & -0.07 & -0.08 \\
\hline

BALANCED Run 4
& DBP & -0.08 & 0.00 \\
& SBP & -0.07 & 0.00 \\
\hline

BALANCED Run 5
& DBP & -0.03 & 0.00 \\
& SBP & -0.02 & 0.00 \\
\hline

\end{tabular}}
\end{table}

\begin{table}[htb!]
\centering
\caption{Paired comparison of predicted uncertainty between test examples with and without LEDA applied (T2 and T1).
$\Delta$ is the change in uncertainty.}
\label{tab:label_noise_5}
\scriptsize
\begin{tabular}{llcccc}
\hline
\textbf{Experiment} & \textbf{Target}
& Mean $\boldsymbol{\Delta}$
& \textbf{Median $\boldsymbol{\Delta}$}
& $\boldsymbol{|\Delta|}$
& $\boldsymbol{\%(\Delta > 0)}$ \\
\hline

LEDA Run 1
& DBP & 15.04&15.25 &15.04 &100 \\
& SBP &15.20 &15.41 &15.20 &100 \\
\hline

LEDA Run 2
& DBP & 13.04 &13.18 &13.04 &100 \\
& SBP & 14.30 & 14.47 & 14.30 & 100\\
\hline

LEDA Run 3
& DBP & 15.97&16.30 &15.97 &100 \\
& SBP &16.07 & 16.37&16.07 &100 \\
\hline

LEDA Run 4
& DBP & 9.91&10.15 &9.91&100 \\
& SBP & 10.13 &10.37 &10.13 &100 \\
\hline

LEDA Run 5
& DBP &10.73 &10.98 &10.73 &100 \\
& SBP &11.24 &11.49 &11.24 &100 \\
\hline

NONLEDA Run 1
& DBP & 4.80 & 2.29 & 4.87&86 \\
& SBP & 5.00 & 2.33 & 5.09 &84 \\
\hline

NONLEDA Run 2
& DBP &-9.40 &-5.28 &9.67 &20 \\
& SBP & -9.36& -5.10&9.67 &21 \\
\hline

NONLEDA Run 3
& DBP & 0.30&0.10 &0.78 &54 \\
& SBP & 0.33 &0.13 &0.83 & 55\\
\hline

NONLEDA Run 4
& DBP &-6.12 &-2.96 &6.12 &1 \\
& SBP &-6.32 &-3.04 & 6.32&1 \\
\hline

NONLEDA Run 5
& DBP & -0.40&-0.005 &0.62 &50 \\
& SBP &-0.43 &-0.01 &0.66 & 49\\
\hline

BALANCED Run 1
& DBP & 1.88 & 1.87 &2.02 &90 \\
& SBP & 2.20 & 2.20& 2.31&93 \\
\hline

BALANCED Run 2
& DBP &0.23 &0.15 &0.48 &63 \\
& SBP &0.23 &0.15 &0.47 & 63\\
\hline

BALANCED Run 3
& DBP & -0.13&-0.08 & 0.47&42 \\
& SBP & -0.11&-0.07 &0.50 &43 \\
\hline

BALANCED Run 4
& DBP &-0.13 &-0.25 &0.64 &34 \\
& SBP &-0.13 &-0.25 & 0.64&34 \\
\hline

BALANCED Run 5
& DBP &-0.04 &-0.11 &0.29 &30 \\
& SBP &-0.04 &-0.11 &0.31 &31 \\
\hline

\end{tabular}
\end{table}

\begin{table*}[h]
\centering
\caption{MAE comparison across experiments. Population averages for SBP: $115.48 \pm 18.92$ mmHg and DBP: $62.92 \pm 12.08$ mmHg.}
\label{tab:mae_comparison_5}
\scriptsize
\begin{tabular}{lcccc}
\hline
\textbf{Experiment} & \textbf{DBP MAE} & \textbf{DBP Uncert.} & \textbf{SBP MAE} & \textbf{SBP Uncert.} \\
\hline
LEDA Run 1 (T1)  & 8.07 & 178.8 &  11.80&  184.2\\
LEDA Run 2 (T1)  &8.10  & 192.5 &11.72  & 198.5 \\
LEDA Run 3 (T1)  &8.14  &230.5  &11.95  & 247.5 \\
LEDA Run 4 (T1)  &8.21  &166.7  &12.02  & 176.0 \\
LEDA Run 5 (T1)  &8.13   & 178.0  &11.93  &  185.8\\
LEDA Run 1 (T2)      & 8.36  & 193.9   & 12.82 & 199.4  \\
LEDA Run 2 (T2)      &8.23  &205.6  & 11.98 & 212.8\\
LEDA Run 3 (T2)      &8.10  &246.5   & 11.88 & 263.5  \\
LEDA Run 4 (T2)      &8.26  & 176.6 & 12.19 & 186.1 \\
LEDA Run 5 (T2)      &8.41  &188.8  &12.60  &  197.1\\
\hline

NONLEDA Run 1 (T1)  & 8.15  & 184.09 & 12.02 & 188.06  \\
NONLEDA Run 2 (T1)  &8.04  &164.08  &11.75  &  169.31 \\
NONLEDA Run 3 (T1)  & 8.16 & 149.61 & 12.09 & 161.94 \\
NONLEDA Run 4 (T1)  & 8.07 & 163.73 & 11.80 & 172.36 \\
NONLEDA Run 5 (T1)  & 8.10 & 150.79 & 12.01 & 158.32 \\

NONLEDA Run 1 (T2)      & 8.40 & 188.90  & 12.86  & 193.07 \\
NONLEDA Run 2 (T2)      &9.42  &154.68  &14.52  & 159.96  \\
NONLEDA Run 3 (T2)      & 8.14 & 149.91 & 12.07 & 162.27 \\
NONLEDA Run 4 (T2)      & 8.47 & 157.61 & 12.49 & 166.04 \\
NONLEDA Run 5 (T2)      & 8.10 & 150.39 & 12.03 & 157.89 \\

\hline
BALANCED Run 1 (T1)  & 8.15 & 184.13 & 11.88 & 188.77 \\
BALANCED Run 2 (T1)  & 8.08 & 166.52 & 11.77 & 171.39 \\
BALANCED Run 3 (T1)  & 8.20 & 153.07 & 11.98 & 165.90 \\
BALANCED Run 4 (T1)  & 8.04 & 171.15 & 11.81 & 180.49 \\
BALANCED Run 5 (T1)  & 8.05 & 157.92 & 12.10 & 165.38 \\

BALANCED Run 1 (T2)      & 8.15 & 186.01 & 11.93 & 190.98 \\
BALANCED Run 2 (T2)      & 8.07 & 166.75 & 11.77 & 171.62 \\
BALANCED Run 3 (T2)      & 8.20 & 152.94 & 11.97 & 165.79 \\
BALANCED Run 4 (T2)      & 8.04 & 171.02 & 11.81 & 180.36 \\
BALANCED Run 5 (T2)      & 8.05 & 157.87 & 12.10 & 165.34 \\

\hline

\end{tabular}
\end{table*}

The magnitude of the shift in uncertainty is comparatively smaller for the EXP:BALANCED case (all runs have $<2\%$ shift for the mean in Table \ref{tab:shift_comparison_5}), which suggests that LEDA alone has a minor effect on predicted uncertainty when introduced as a balanced feature. Also, the sign of the shift varies across runs, which also suggests it may not consistently increase uncertainty. 

The LEDA augmentations found in T2 are OOD features for EXP:NONLEDA. Their presence resulted in substantial shifts in uncertainty magnitude more comparable to those observed for EXP:LEDA, though Run 3 and 5 produced much less substantial shifts in magnitude akin to that observed in EXP:BALANCED. The fraction of T2 examples with larger uncertainties than their T1 counterparts was smaller for all runs than that achieved in EXP:LEDA. This suggests that LEDA can have a substantial effect on uncertainty when introduced as an OOD feature, but that this effect is not consistent in magnitude or direction. This also raises concerns over whether estimated uncertainties can be a reliable indicator of OOD inputs \cite{schwaiger2020uncertainty}.

The reported uncertainty magnitudes and MAE values (Table \ref{tab:shift_comparison_5} and Table \ref{tab:mae_comparison_5}) suggest that some changes in uncertainty may be attributed in part to significant changes in accuracy, but not in all cases. For example, in EXP:LEDA Run 1 LEDA substantially increases MAE along with uncertainty magnitude, so part of the uncertainty increase may reflect genuine degradation in prediction quality. Conversely, in EXP:LEDA Run 3, applying LEDA increases uncertainty for all examples despite slightly \textit{reducing} MAE, suggesting that feature associations may drive shifts in uncertainty magnitude. These mixed behaviours support the interpretation that the predicted variance is sensitive both to task-relevant prediction difficulty and to feature associations learned during training. MAE values in these experiments are notably higher than in the case reported in other works where label distributions were not augmented (e.g. \cite{bench2025uncertainty}), which may influence the calibration of the predicted uncertainties (predictive task performance was shown to influence calibration in \cite{bench2026systematic}); nonetheless, we achieve comparable Expected Normalised Calibration Error (ENCE) \cite{levi2022evaluating} values (see Fig. \ref{fig:ences_5} in Appendix \ref{sec:err_mag}). Calibration is somewhat consistent across the different experiments, which suggests that the ENCE is not particularly sensitive to the shifts in uncertainty. Qualitatively similar insights are observed for a version of the model trained with 30\% dropout (see Appendix \ref{sec:append_30}), which provides evidence of that the effects are consistent.

\subsection{Interpretation of feature associations in learned uncertainty}
\label{sec:causal_uq_interpretation}

EXP:LEDA provides a controlled example of how a feature association can be incorporated into learned uncertainty. At test time, LEDA is applied without introducing the corresponding label noise. The detectable cue (LEDA) remains while removing its training-time relationship with the added label noise.

A persistent increase in predicted variance under this intervention indicates that the model has encoded the association between LEDA and target variance, rather than determining whether the underlying label-noise mechanism is present (which is not possible given the modelling approach/lack of causal interpretation). The substantially smaller uncertainty response in EXP:BALANCED, where LEDA is present during training but is not informative of label-noise variance, supports this interpretation. 

\subsection{Limitations}
\label{sec:lim}
This study considers a single regression task (SBP and DBP predicted simultaneously), dataset, architecture, and uncertainty quantification technique. The results therefore demonstrate a failure mode of GNLL regression in this setting, rather than establishing that the same behaviour occurs for all uncertainty quantification methods or application domains. LEDA is also a deliberately simple synthetic intervention. Although this enables precise paired comparisons, the feature may be easier to detect than realistic measurement artefacts, and its introduction changes predictive error in some runs. The observed uncertainty response may therefore reflect both training-specific feature associations and genuine changes in prediction difficulty.

The imposed Gaussian label noise is not intended to reproduce a comprehensive simulation of physiological or measurement variability in blood pressure data. In addition, the training data uses a split where samples from the same subject may occur across the different sets. Future work should evaluate more realistic artefacts, splits, additional architectures and uncertainty quantification methods, and a larger number of training runs. Finally, the intervention measures the sensitivity of predicted uncertainty to a controlled feature, but does not directly identify how that feature is represented internally. The results should therefore be interpreted as evidence of the training context-dependence of uncertainty rather than identification of a general causal mechanism. Nonetheless, causal analysis may help facilitate identification of relevant feature associations to guide formulation of effective evaluations/studies of the generalisability of uncertainty reliability. 

\section{Conclusion}
We investigated whether feature associations introduced during training can have a significant effect on the magnitudes of predicted uncertainty. Through a synthetic feature intervention, we show that the same feature can produce different effects on uncertainty magnitude depending on its training context.

Our results suggest that feature associations in the training set can influence uncertainty magnitude, and therefore, should ideally be accounted for when evaluating the quality of uncertainties. It then follows that learned uncertainty should not automatically be interpreted as an intrinsic measure of task difficulty or data quality. Broadly, this also motivates the need for causal analysis in the evaluation of predicted uncertainties to uncover feature associations, and control for them when evaluating uncertainty reliability.

\section*{Acknowledgments}
\thanks{The project (22HLT01 QUMPHY) has received funding from the European Partnership on Metrology, co-financed from the European Union’s Horizon Europe Research and
Innovation Programme and by the Participating States. Funding for NPL was provided by Innovate UK under the Horizon Europe Guarantee Extension, grant number 10084125. The project 22HLT05 MAIBAI has received funding from the European Partnership on Metrology, co-financed from the European Union’s Horizon Europe Research and Innovation Programme and by the Participating States. Funding for the UK partners was provided by Innovate UK under the Horizon Europe Guarantee Extension}

\bibliography{iclr2027_conference}
\bibliographystyle{iclr2027_conference}

\appendix
\clearpage
\section{ENCE}
\begin{figure}[h!]
    \centering
    \includegraphics[width=0.8\linewidth]{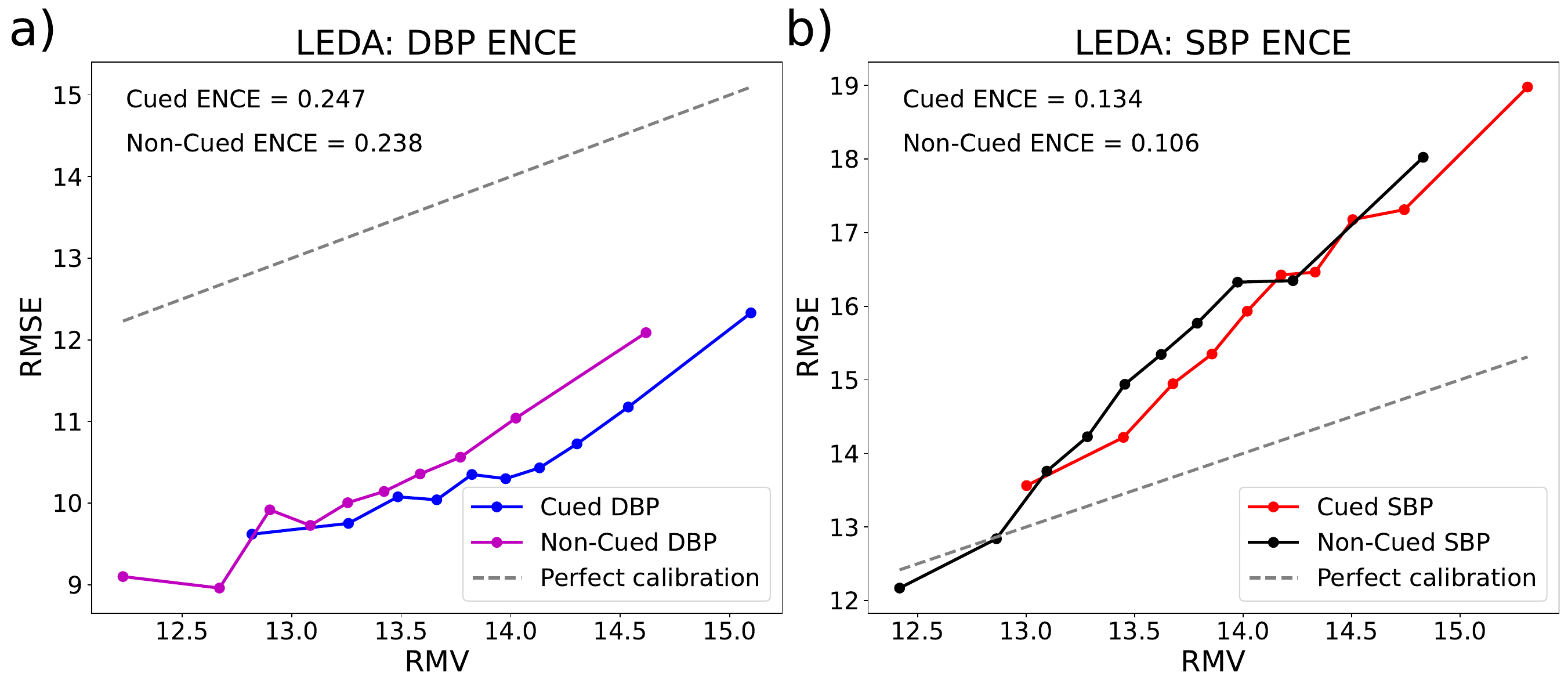}
    \includegraphics[width=0.8\linewidth]{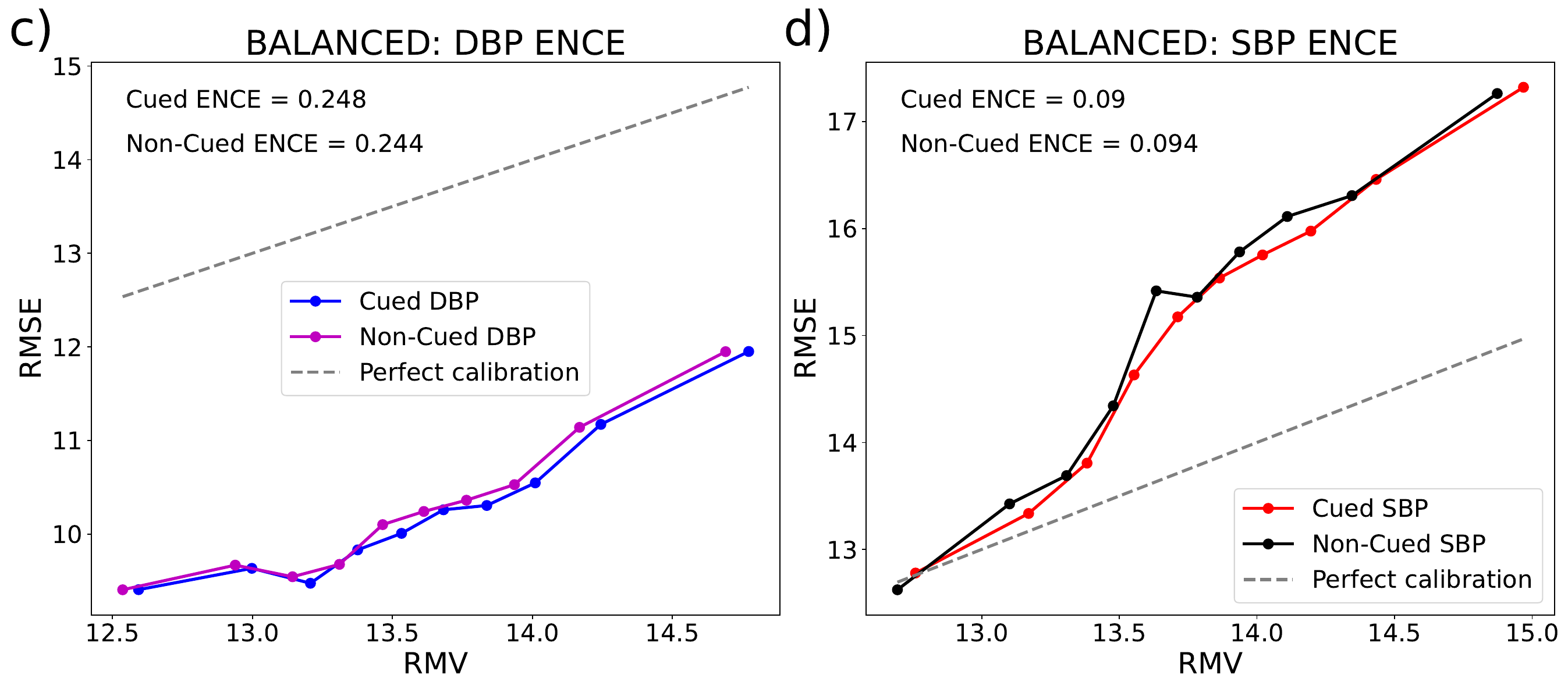}
    \includegraphics[width=0.8\linewidth]{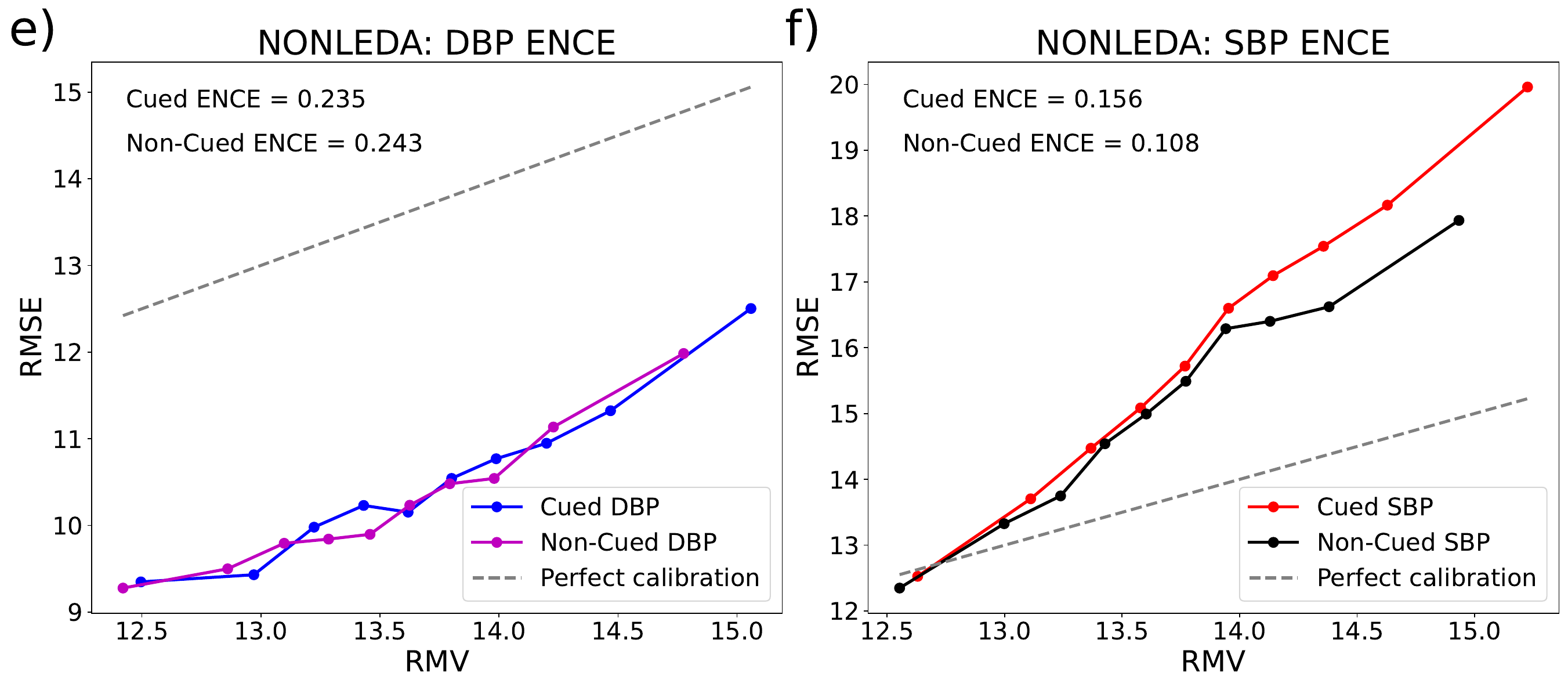}
    \caption{ENCE reliability diagrams for Run 1 of each experiment. RMV is root mean predicted variance of each bin, while the RMSE is the corresponding root mean squared prediction error. Calibration (evidenced by having small differences in RMV and RMSE in each bin) is consistently poorer for DBP values. Calibration quality is comparable across the different experiments. Here cued refers to T2 examples, where non-cued refers to T1 examples.}
    \label{fig:ences_5}
\end{figure}

\label{sec:err_mag}
Here we provide ENCE scores for the experiments (Fig. \ref{fig:ences_5}).
\newpage
\section{Results for 30\% dropout model}
\label{sec:append_30}
\begin{table*}[!ht]
\centering
\caption{Percentage change in uncertainty and MAE after applying LEDA for the model trained with 30 \% dropout. Positive values indicate an increase for the T2 signals relative to the T1 signals.}
\label{tab:shift_comparison}
\begin{tabular}{llcc}
\hline
\textbf{Experiment} & \textbf{Target}
& \textbf{Mean Uncertainty Shift (\%)}
& \textbf{MAE Shift (\%)} \\
\hline

LEDA Run 1
& DBP & 3.39 & -2.08 \\
& SBP & 3.41 & -3.29 \\
\hline

LEDA Run 2
& DBP & 6.24 & 8.32 \\
& SBP & 6.34 & 13.97 \\
\hline

LEDA Run 3
& DBP & 5.31 & -0.94 \\
& SBP & 5.14 & 1.33 \\
\hline

BALANCED Run 1
& DBP & 0.09 & -0.23 \\
& SBP & 0.09 & -0.38 \\
\hline

BALANCED Run 2
& DBP & 0.07 & 0.00 \\
& SBP & 0.06 & 0.15 \\
\hline

BALANCED Run 3
& DBP & 0.05 & -0.12 \\
& SBP & 0.05 & -0.08 \\
\hline

NONLEDA Run 1
& DBP & 0.09 & -0.24 \\
& SBP & 0.08 & -0.39 \\
\hline

NONLEDA Run 2
& DBP & 1.73 & 6.74 \\
& SBP & 1.81 & 8.70 \\
\hline

NONLEDA Run 3
& DBP & 2.64 & 0.60 \\
& SBP & 2.60 & 3.37 \\
\hline

\end{tabular}
\end{table*}

\begin{table*}[!h]
\centering

\label{tab:results}
\caption{Paired comparison of predicted uncertainty between test examples with and without LEDA applied (T2 and T1) for the model trained with 30\% dropout.
$\Delta$ is the change in uncertainty.}
\begin{tabular}{llcccc}
\hline
\textbf{Experiment} & \textbf{Target} 
& Mean $\boldsymbol{\Delta}$ 
& \textbf{Median $\boldsymbol{\Delta}$ } 
& $\boldsymbol{|\Delta|}$ 
& $\boldsymbol{\%(\Delta > 0)}$  \\
\hline

\hline
LEDA Run 1
& DBP
& +5.75 
& +5.67 
& 5.75 
& 100.00\% \\

& SBP
& +6.11 
& +6.02 
& 6.11 
& 100.00\% \\
\hline
LEDA Run 2
& DBP
& +11.39 
& +11.61 
& 11.39 
& 100.00\% \\

& SBP
& +11.92 
& +12.17 
& 11.92 
& 100.00\% \\
\hline
LEDA Run 3

& DBP
& +10.81 
& +11.84 
& 10.81 
& 99.99\% \\

& SBP
& +10.67 
& +11.66 
& 10.67 
& 99.99\% \\

\hline
BALANCED Run 1
& DBP
& +0.28 
& +0.11 
& 1.08 
& 54.79\% \\

& SBP
& +0.30 
& +0.12 
& 1.16 
& 54.74\% \\
\hline
BALANCED Run 2
& DBP
& +0.16 
& -0.42 
& 1.58 
& 37.23\% \\

& SBP
& +0.15 
& -0.46 
& 1.67 
& 36.91\% \\
\hline
BALANCED Run 3
& DBP
& +0.10 
& +0.03 
& 0.38 
& 52.96\% \\

& SBP
& +0.10 
& +0.03 
& 0.38 
& 52.88\% \\
\hline
NONLEDA Run 1
& DBP
& +0.12 
& +0.02 
& 0.51 
& 51.64\% \\

& SBP
& +0.12 
& +0.02 
& 0.54 
& 51.43\% \\
\hline
NONLEDA Run 2
& DBP
& +2.63 
& +3.25 
& 2.97 
& 69.01\% \\

& SBP
& +2.82 
& +3.51 
& 3.22 
& 68.16\% \\
\hline
NONLEDA Run 3

& DBP
& +6.68 
& +8.74 
& 6.73 
& 91.21\% \\

& SBP
& +6.77 
& +8.78 
& 6.82 
& 91.94\% \\

\end{tabular}

\label{tab:label_noise}
\end{table*}

For the 30\% dropout model, the same qualitative trends in the shifts in uncertainty as for the 5 \% dropout model are observed (see Tables \ref{tab:shift_comparison} \ref{tab:label_noise} \ref{tab:mae_comparison} \ref{tab:uncert_comparison}), although the EXP:NONLEDA condition shows stronger positive shifts in some runs, reinforcing the conclusion that OOD-induced uncertainty responses can be substantial but optimisation-dependent.
\begin{table}[t]
\centering
\caption{MAE comparison across experiments for the model trained with 30\% dropout.}
\label{tab:mae_comparison}
\begin{tabular}{lcc}
\hline
\textbf{Experiment} & \textbf{DBP MAE} & \textbf{SBP MAE} \\
\hline
LEDA Run 1 (T1) & 8.65 & 13.37 \\
LEDA Run 2 (T1) & 8.41 & 12.81\\
LEDA Run 3 (T1)  & 8.49 & 12.75 \\
LEDA Run 1 (T2) & 8.47 &12.93 \\
LEDA Run 2 (T2) & 9.11 & 14.60 \\
LEDA Run 3 (T2)      & 8.41 & 12.92 \\

\hline
BALANCED Run 1 (T1)      &  8.75   & 13.10    \\
BALANCED Run 2 (T1)   & 8.64   & 13.42    \\
BALANCED Run 3 (T1)   & 8.45  & 12.59    \\
BALANCED Run 1 (T2)       & 8.73   & 13.05    \\
BALANCED Run 2 (T2)       & 8.64   & 13.44    \\
BALANCED Run 3 (T2)    & 8.44   & 12.58    \\
\hline
NONLEDA Run 1 (T1)      &  8.43   & 12.91    \\
NONLEDA Run 2 (T1)   & 9.50   & 15.28    \\
NONLEDA Run 3 (T1)   & 8.37  & 12.48   \\
NONLEDA Run 1 (T2)       & 8.41   & 12.86    \\
NONLEDA Run 2 (T2)       & 10.14   & 16.61    \\
NONLEDA Run 3 (T2)    & 8.42   & 12.90    \\
\hline
\end{tabular}
\end{table}

\begin{table}[ht]
\centering
\caption{Uncertainty comparison across experiments for the model trained with 30\% dropout.}
\label{tab:uncert_comparison}
\begin{tabular}{lcc}
\hline
\textbf{Experiment} & \textbf{DBP uncert} & \textbf{SBP uncert} \\
\hline
LEDA Run 1 (T1) & 169.82 & 179.38 \\
LEDA Run 2 (T1) & 182.32 & 188.26\\
LEDA Run 3 (T1)  & 203.22 & 207.73 \\
LEDA Run 1 (T2) & 175.57 &185.49 \\
LEDA Run 2 (T2) & 193.70 & 200.19 \\
LEDA Run 3 (T2)      & 214.02 & 218.40 \\
\hline
BALANCED Run 1 (T1)       & 306.37   & 327.72    \\
BALANCED Run 2 (T1)   & 233.01   & 241.41   \\
BALANCED Run 3 (T1)   & 205.11  & 208.96    \\
BALANCED Run 1 (T2)      &  306.65   & 328.01    \\
BALANCED Run 2 (T2)       & 233.17   & 241.55    \\
BALANCED Run 3 (T2)    & 205.21   & 209.06    \\

\hline
NONLEDA Run 1 (T1)      &  135.75   & 143.25    \\
NONLEDA Run 2 (T1)   & 151.49   & 155.47    \\
NONLEDA Run 3 (T1)   & 252.92  & 259.51   \\
NONLEDA Run 1 (T2)       & 135.87   & 143.37    \\
NONLEDA Run 2 (T2)       & 154.11   & 158.29    \\
NONLEDA Run 3 (T2)    & 259.60   & 266.27    \\
\hline
\end{tabular}
\end{table}



\clearpage
\section{VitalDB data information}
\label{sec:moreinfo}
The study uses the VitalDB component of PulseDB, as reported in \cite{bench2025uncertainty}. PulseDB is based on physiological waveform data obtained from the MIMIC-III Waveform Database Matched Subset and VitalDB. The PulseDB Vital data used in this study are made available under the Creative Commons Attribution-NonCommercial-ShareAlike 4.0 International licence (CC BY-NC-SA 4.0). The data were used for non-commercial academic research in accordance with the licence terms. Some of the code used here was modified from that reported in \cite{bench2025uncertainty} under the Apache License 2.0.

\end{document}